\pdfoutput=1
\documentclass[11pt]{article}

\usepackage[preprint]{acl}

\usepackage{times}
\usepackage{latexsym}
\usepackage[T1]{fontenc}
\usepackage[utf8]{inputenc}
\usepackage{microtype}
\usepackage{inconsolata}

\usepackage{booktabs}
\usepackage{graphicx}
\usepackage{xcolor}
\usepackage{amsmath}
\usepackage{tikz}
\usetikzlibrary{calc,backgrounds}

\usepackage{fancyvrb}
\fvset{frame=single, framesep=6pt, rulecolor=\color{black!45},
       fontsize=\footnotesize, commandchars=\\\{\}}

\title{Is the Model to Blame?\\
       Auditing Column Errors in Text-to-SQL}

\author{Sepideh Entezari Maleki, Mohammadreza Pourreza, Davood Rafiei \\
  University of Alberta, Edmonton, AB, Canada \\
  \texttt{\{sentezar, pourreza, drafiei\}@ualberta.ca}}

\begin{document}
\maketitle

\begin{abstract}
Text-to-SQL models are evaluated by comparing the result of each
generated query with that of a single reference query, so any difference
is counted as an error of the model. However, when a generated query uses a different column from
the reference, the cause may lie in the schema, which can store the
same information in two columns, or in the question, whose wording can
allow more than one reading. In this paper, we audit the column
substitutions that one LLM makes on the BIRD development set and
attribute each of them to the schema, the question or the model. Our
audit shows that $61.2\%$ of the substitutions that receive a cause come
from ambiguity rather than from the model, and $54.5\%$ when the
substituted column must also answer the question at the level of detail
it asks for. Judges from three model families give shares between
$52.0\%$ and $57.3\%$ on the substitutions that all three decide, and
the labels agree with human annotators. On a benchmark with planted
ambiguity, the audit rarely blames the model.
These results suggest that error analyses that count every wrong column
as a model error overstate the errors of the model.
\end{abstract}

\section{Introduction}

Large language models (LLMs) have made rapid progress in translating
natural language questions into SQL, and benchmarks such as
Spider~\citep{yu2018spider} and BIRD~\citep{li2024bird} are commonly used
to measure this progress. These benchmarks compare a generated query
with a single reference query, and execution accuracy counts the
generated query as wrong whenever its result differs from that of the
reference. However, this score only tells us whether a query failed and
not why it failed. \citet{pourreza2023evalcrossdomain} show that
benchmark questions often admit more than one valid query, suggesting
that part of what is counted as failure is not a failure of the model.
A key question in this context is how large this part is. In this
paper, we study this question for one kind of disagreement on BIRD, a
generated query that reads a different column from the reference. A generator surfaces only some of the columns that a schema or a question leaves open, so our audit finds only part of the ambiguity in BIRD.

Figure~\ref{fig:examples} shows three such substitutions. In the first
example, the schema stores the fastest lap of each race entry as text
and the duration of every lap in milliseconds, so the lap record can be
computed from either column. We refer to this case as \emph{schema
ambiguity} (SA). In the second example, the word ``popularity'' can
refer to the number of views or to the score of a post, so the question
itself allows both columns. We refer to this case as \emph{question
ambiguity} (QA). In the third example, the question asks for an average
salary and the model reads a transaction amount, which is a \emph{model
error} (ME). Execution accuracy counts all three as failures of the model, although
only in the third is the choice of column clearly an error.

\begin{figure}[t]
\centering
\definecolor{exCardFill}{HTML}{F1EFE8}\definecolor{exCardLine}{HTML}{5F5E5A}
\definecolor{exInk}{HTML}{2C2C2A}\definecolor{exMuted}{HTML}{5F5E5A}
\definecolor{exBadgeFill}{HTML}{EEEDFE}\definecolor{exBadgeLine}{HTML}{534AB7}
\definecolor{exBadgeInk}{HTML}{26215C}\definecolor{exHiInk}{HTML}{3C3489}
\definecolor{exRefFill}{HTML}{E1F5EE}\definecolor{exRefLine}{HTML}{0F6E56}
\definecolor{exRefInk}{HTML}{085041}
\definecolor{exGenFill}{HTML}{FAECE7}\definecolor{exGenLine}{HTML}{993C1E}
\definecolor{exGenInk}{HTML}{712B13}
\definecolor{exWhyFill}{HTML}{E6F1FB}\definecolor{exWhyLine}{HTML}{185FA5}
\definecolor{exWhyInk}{HTML}{0C447C}
\newcommand{\exHi}[1]{\textcolor{exHiInk}{\emph{#1}}}
\newcommand{\exCase}[7]{%
  \node[exQ] (#1q) at ($(#1top)+(21pt,-8.6pt)$) {\strut#3\strut};
  \node[exBadge] at ($(#1top)+(4pt,-8.6pt)$) {#2};
  \node[exLab] (#1r) at ($(#1q.south west)+(0,-8.9pt)$) {reference};
  \node[exRef] at ($(#1r.base west)+(31pt,0)$) {#4};
  \node[exLab] (#1g) at ($(#1r.base west)+(0,-10.5pt)$) {generated};
  \node[exGen] at ($(#1g.base west)+(31pt,0)$) {#5};
  \node[exTag] at ($(#1g.base -| exR)+(-4pt,5.25pt)$) {#6};
  \node[exWhy] (#1w) at ($(#1g.base west)+(0,-11pt)$) {\strut#7\strut};
  \coordinate (#1bot) at ($(#1w.south -| exR)+(0,-3pt)$);
  \begin{scope}[on background layer]
    \draw[exCard] (#1top -| exL) rectangle (#1bot);
  \end{scope}}
\begin{tikzpicture}[
  font=\scriptsize, inner sep=0pt, outer sep=0pt,
  exCard/.style={draw=exCardLine, fill=exCardFill, line width=0.4pt,
    rounded corners=2.5pt},
  exBadge/.style={anchor=base west, draw=exBadgeLine, fill=exBadgeFill,
    text=exBadgeInk, line width=0.4pt, rounded corners=1.5pt,
    font=\scriptsize\bfseries, minimum width=14pt, text height=4.7pt,
    text depth=0pt, inner ysep=1.6pt},
  exQ/.style={anchor=base west, text width=\columnwidth-25pt, align=left,
    text=exInk},
  exLab/.style={anchor=base west, text=exMuted},
  exChip/.style={anchor=base west, line width=0.4pt, rounded corners=1.2pt,
    font=\scriptsize\ttfamily, inner xsep=1.6pt, inner ysep=1pt,
    text height=5pt, text depth=1.4pt},
  exRef/.style={exChip, draw=exRefLine, fill=exRefFill, text=exRefInk},
  exGen/.style={exChip, draw=exGenLine, fill=exGenFill, text=exGenInk},
  exTag/.style={exChip, anchor=base east, font=\scriptsize,
    draw=exWhyLine, fill=exWhyFill, text=exWhyInk, inner xsep=2pt},
  exWhy/.style={anchor=base west, text width=\columnwidth-25pt, align=left,
    text=exWhyInk},
]
\coordinate (exO) at (0,0);
\coordinate (exL) at (0.2pt,0);
\coordinate (exR) at (\columnwidth-0.2pt,0);
\coordinate (exW) at (\columnwidth,0);
\coordinate (atop) at (0,-0.2pt);
\exCase{a}{SA}
  {``What is the \exHi{lap record} for the Austrian Grand Prix Circuit?''}
  {results.fastestLapTime}{lapTimes.milliseconds}{schema}
  {Each race entry's fastest lap as text, and every lap in milliseconds.}
\coordinate (btop) at ($(abot -| exO)+(0,-5pt)$);
\exCase{b}{QA}
  {``What is the title of the post that is owned by csgillespie and has
   the \exHi{highest popularity}?''}
  {posts.ViewCount}{posts.Score}{question}
  {Popularity can mean views or score.}
\coordinate (ctop) at ($(bbot -| exO)+(0,-5pt)$);
\exCase{c}{ME}
  {``List out the no.\ of districts that have \exHi{female average salary}
   is more than 6000 but less than 10000?''}
  {district.A11}{trans.amount}{model}
  {A transaction amount is not an average salary.}
\pgfresetboundingbox
\useasboundingbox (0,0) rectangle ($(cbot -| exW)+(0,-0.2pt)$);
\end{tikzpicture}
\caption{Three column substitutions from BIRD. Each generated query
returns a different result from the reference, so execution accuracy counts all three as errors, but only in the last
is the choice of column an error of the model.}
\label{fig:examples}
\end{figure}

Prior work on ambiguity in text-to-SQL has mostly focused on
constructing ambiguous data or resolving
ambiguity~\citep{ding2025ambisql,pham2026valasql,soma2026sql}, and
robustness benchmarks perturb the question or the
schema~\citep{chang2023drspider,zhang2025evoschema}.
AmbiQT~\citep{bhaskar2023ambiqt} and
AMBROSIA~\citep{saparina2024ambrosia} build databases and questions with
planted ambiguity, and PRACTIQ~\citep{dong2025practiq} adds ambiguous
and unanswerable turns to conversations. While these datasets are
useful for testing models, they do not show how much ambiguity is
already present in the errors reported by existing benchmarks. Other studies examine whether the reference queries themselves are
wrong~\citep{wretblad2024noise,jin2026broken}, replace execution
accuracy with an LLM that judges whether a generated query is
acceptable~\citep{kim2025flex}, or use the disagreement
among sampled queries as a signal of
uncertainty~\citep{wang2023selfconsistency,kuhn2023semanticuncertainty,lee2025mcssql,entezari2025confidence}.
In contrast, we use the disagreement between a generated query and the
reference to find substitutions that occur naturally, and we assign
each of them a cause. A cause says whether a mismatch comes from the schema, the question or
the model, which a corrected score alone does not.

Assigning a cause requires judgment. Rather than asking an LLM directly
whether a substitution is ambiguous, we break this judgment into small
steps whose answers can be inspected, and we add checks on the stored
data for the cases that the data can decide (\S\ref{sec:pipeline}).

Our main contributions are as follows. (1)~We propose a taxonomy that
separates two kinds of ambiguity that are not the fault of the model from model errors (\S\ref{sec:taxonomy}). (2)~We design an audit
pipeline in which the judge reports facts and a rule assigns the label
(\S\ref{sec:pipeline}). (3)~We audit 283 column substitutions on BIRD
and validate the labels against three human annotators, judges from two
other model families and the planted ambiguity of AmbiQT
(\S\ref{sec:results}). 

\section{Causes of a Column Substitution}
\label{sec:taxonomy}

We call a column substitution a \emph{swap}. A swap is a pair of
columns $(A, B)$ in which the reference fills a query role, such as a
projection, a filter, a join, or a grouping or ordering key, with $A$,
and the generated query fills the same role with $B$. We assign each
swap one of three causes. The first two are ambiguities in the input,
either in the schema or in the question, and they are not the fault of
the model. In terms of uncertainty, they are aleatoric, since no model can resolve them from the question and the schema alone, whereas model errors are largely
epistemic~\citep{hullermeier2021aleatoric}, a distinction that
\citet{ziletti2026clues} also draw for text-to-SQL.

\paragraph{Schema ambiguity (SA).}
The schema holds two representations of the same underlying quantity or
entity, so that either column can supply it, after aggregation or
conversion if needed. The two columns differ at most in the level of
detail (a monthly total and single transactions), in unit or format (a
lap time stored as the text \texttt{1:27.452} or as \texttt{87452}
milliseconds), or in encoding (a code and its label). Two columns that
only hold values of the same type, such as two different player ratings,
record different quantities. Similarly, columns that share a name but
describe different kinds of entities, such as \texttt{posts.Score} and
\texttt{comments.Score}, do not count as SA. Unlike question ambiguity,
SA can remain even when the request fully specifies the information it
wants. SA is a property of the schema, so we decide it without the
question. A question can still ask for a level of detail that only one
of the two columns supplies, such as a single transaction rather than a
monthly total, and \S\ref{sec:results} checks each SA swap against its
question. An SA or QA label makes the choice of column defensible, not
the generated query correct as a whole. It marks a column choice worth
inspecting, and the joins, filters and aggregation of the query still
need evaluation.

\paragraph{Question ambiguity (QA).}
The two columns hold different information, but a phrase in the
question allows both readings. In this case, a single clarifying
question to the user would determine which column is intended.

\paragraph{Model error (ME).}
The schema and the question are clear, and nothing in the question
supports the substituted column.

\paragraph{Equivalent swaps.}
Some swaps change how a query is written but not what it means. For the
question ``How many matches in the 2008/2009 season were held in
Belgium?'', the reference finds the country of each match through
\texttt{Match.country\_id}, while the generated query goes through the
match's league and uses \texttt{League.country\_id}
(App.~\ref{app:checks} shows both queries). Each league belongs to one
country, and the two columns agree on all 25,979 matches in the
database, so both queries return the same answer. They are two ways of writing the
same reading of the question, whereas under SA or QA the two columns can
give different answers. We remove
equivalent swaps before labelling.

\paragraph{Undecided swaps and wrong references.}
When nothing in the question supports either column, there is no
evidence for any cause, and we leave the swap \emph{undecided}. We do the
same when only the substituted column fits the question. In that case
the error lies in the reference. The references of BIRD are known to contain errors~\citep{wretblad2024noise,jin2026broken}, and such a swap is neither an
ambiguity nor a model error. We label only the choice of column, so errors elsewhere in the
reference or in the generated query, such as a wrong condition or join,
do not affect the label.

\section{Audit Pipeline}
\label{sec:pipeline}

\paragraph{Stage 1: Swaps.}
We generate three queries for each question with \texttt{gpt-4.1-mini}
at temperatures $0.2$, $0.4$ and $0.7$, covering 1,477 of the 1,534 BIRD
development questions over all 11 databases (the 57 missing questions all
come from \texttt{financial}, App.~\ref{app:perdb}). Several samples let the
generator show more than one plausible column for the same question,
and such alternatives are where ambiguity can appear. The generator receives
the question and the schema but not the evidence notes of BIRD. These notes are written together with the reference and often name the intended column. BIRD itself reports results both with and without these
notes~\citep{li2024bird}, and App.~\ref{app:extra} repeats the run with
them. We parse each query into columns tagged with their roles,
and an LLM matcher (\texttt{gpt-4.1-mini}) pairs the reference and generated columns that fill the same role. We extract swaps from all generated queries, whether or not execution
accuracy marks them as wrong. Of the 2,315 column-level differences between the two queries, 323
are swaps, and 283 remain after we drop 40 whose match is unclear.

\paragraph{Stage 2: Removing equivalent swaps.}
We treat a swap as equivalent when its two columns hold the same value
on the rows that a query joins, so that either column leads to the same
rows. Three situations allow this. First, when one column is a foreign
key referencing the other, as \texttt{frpm.CDSCode} references
\texttt{schools.CDSCode}, the two hold the same value wherever their
tables are joined on that key. Second, when both columns are foreign
keys referencing the same column, as \texttt{Match.country\_id} and
\texttt{League.country\_id} both reference \texttt{Country.id}, the swap
is equivalent only if the two keys point to the same row. If their two
tables are also connected through another key, as a match is linked to
its league by \texttt{league\_id}, we join them along that key and count
the rows on which the two keys differ (App.~\ref{app:checks}). The
district of an account's branch and that of its client, for instance,
differ on 494 of 5,369 rows, so that swap stays in. If no other key
connects the two tables, the judge decides from the schema whether the
two keys refer to the same row of the referenced table. Third, two
identifiers that appear only in join conditions are equivalent when the
two joins link nearly the same pairs of rows, as \texttt{player\_api\_id}
and \texttt{player\_fifa\_api\_id} do for $99.9\%$ of pairs
(App.~\ref{app:checks}). This step removes 74 swaps and leaves 209.

\paragraph{Stage 3: Labelling.}
This stage labels each remaining swap. It tests first for SA, which
depends only on the schema, and then uses the question. The judge (\texttt{gpt-5-mini}) first describes each column without
seeing the question, naming the entity that the column describes and
the attribute that it records. It then compares the two columns, again with their sample values, and
answers two yes/no questions about the pair. The first asks whether the two columns describe the same kind of entity, and the second asks whether they record the
same information in the sense of \S\ref{sec:taxonomy}. A rule assigns SA
when the columns record the same information and either their names
differ or they describe the same kind of entity. The second condition excludes columns that share a name but describe
different entities (\S\ref{sec:taxonomy}). For
the other swaps, the judge sees the question and copies, separately for
each column, the words that the column answers. We call a column
\emph{anchored} when string search finds these words in the question.
If both columns are anchored by the same phrase, the judge decides
whether this phrase also admits the reading of the substituted column. If it does, the swap is labelled QA, and otherwise ME. If only the reference
column is anchored, or if the two columns are anchored by different
phrases, the swap is labelled ME. If neither column or only the
substituted one is anchored, the swap is undecided
(\S\ref{sec:taxonomy}).

\paragraph{Stage 4: Database checks.}
Four deterministic checks then examine the stored values and override
the judge when they apply (App.~\ref{app:checks}). The \emph{join check}
applies when both columns appear only in join conditions. If the
reference joins along a declared foreign key while the generated query
joins two columns with no declared key between them, and the two joins
link different rows, the swap is labelled ME. The \emph{value check} applies when the generated query compares its
column with a value taken from the question. If this value never occurs
in the generated column but does occur in the reference column, the
generated query looks for the value in a column that cannot hold it,
and the swap is labelled ME. The
\emph{total check} assigns SA when one column equals the sum, or the running sum, of the
other over the rows it covers, as \texttt{budget.spent} equals the sum
of \texttt{expense.cost} for each budget, unless the question asks for a
breakdown that the total cannot provide. Finally, the \emph{same-fact check} assigns SA when two columns encode
the same fact in two ways, one by its value and the other by being
filled. For example, a finish time is recorded exactly for the results
whose status is ``Finished''. In total, these checks change 33 of the 209 labels, 21 to ME and 12 to
SA, and they bring the labels of all three judges closer to the human
annotators (App.~\ref{app:judges}).

\section{Results}
\label{sec:results}

\begin{table}[t]
\centering
\small
\setlength{\tabcolsep}{4pt}
\begin{tabular}{@{}lrlrr@{}}
\toprule
& \multicolumn{2}{c}{\texttt{gpt-5-mini}} & Gemini & Claude \\
\cmidrule(lr){2-3}
\textbf{Cause} & $n$ & \% [95\% CI] & \% & \% \\
\midrule
SA        & 37 & 17.7 [13.1, 23.4] & 18.7 & 18.2 \\
QA        & 72 & 34.4 [28.3, 41.1] & 24.4 & 32.5 \\
ME        & 69 & 33.0 [27.0, 39.6] & 30.6 & 38.8 \\
Undecided & 31 & 14.8 [10.7, 20.3] & 26.3 & 10.5 \\
\midrule
\multicolumn{5}{@{}l}{\emph{Share of ambiguity (SA+QA) among decided swaps}}\\
          & 178 & 61.2 [50.0, 71.6] & 58.4 & 56.7 \\
\bottomrule
\end{tabular}
\caption{Causes of the 209 swaps under three judges, with Wilson intervals for
the labels and a bootstrap over column pairs for the share of
ambiguity. A swap is a question with its reference and substituted
columns, and it counts once however many samples contain it (209 swaps
from 440 occurrences).}
\label{tab:dist}
\end{table}

\paragraph{Distribution.}
Table~\ref{tab:dist} reports the causes of the 209 swaps that remain
after the 74 equivalent swaps ($26.1\%$) are removed. Among the 178 swaps that receive a cause, $61.2\%$ are caused by
ambiguity ($95\%$ CI $[50.0, 71.6]$ from a bootstrap over the 107 column
pairs, since a pair can recur across questions). Over all 209 swaps,
the share is $52.2\%$ if every undecided swap is a model error and
$67.0\%$ if every one is ambiguous. In 20 of the 31 undecided swaps, the
words of the question point only to the substituted column, so the
reference may be wrong, and in the other 11 they point to neither
column. These shares describe the substitutions of one generator in one setting,
not all errors on BIRD.  The share is between $60.5\%$ and $67.4\%$ for each temperature, and
$56.7\%$ when each column pair counts once. Ambiguity causes $71.8\%$ of the decided swaps between two tables but
only $44.1\%$ of those within one table (App.~\ref{app:perdb}).  

\paragraph{SA and the question.}
Stage~3 decides SA from the schema alone, so we also checked each of the
37 SA swaps against its question. Under the definition of
\S\ref{sec:taxonomy}, the two columns hold the same information in 36
of them. In the remaining swap, the judge read a qualifying-session time
and a race lap time as the same information, and all three annotators
labelled it a model error. We then added a stricter condition. The
substituted column must supply the answer at the level of detail that
the question requests, in the direction of the swap, and we check this
on the database. With this condition, 25 of the 37 swaps pass. Nine of
the 11 additional failures come from one column pair, where a
transaction table that covers only four days cannot give the monthly or
yearly totals that the questions ask for. If the 12 swaps count as model
errors, the share of ambiguity is $54.5\%$, and it is $59.6\%$ if the
nine transaction swaps count as QA. The SA example of
Figure~\ref{fig:examples} passes, since both columns give the same lap
record (App.~\ref{app:extra}).

\paragraph{Human annotation.}
Three annotators with working knowledge of SQL labelled a sample of
90 swaps, stratified by the pipeline's label, without access to our labels and without knowing
which query is the reference (App.~\ref{app:annotation}).  The annotators
agree with each other at Fleiss' $\kappa{=}0.80$ on the three causes and
$\kappa{=}0.81$ on ambiguity against model error. Against their majority
label, the pipeline reaches $\kappa{=}0.73$ (bootstrap $95\%$ CI
$[0.60, 0.84]$) on the three causes and $\kappa{=}0.74$ $[0.59, 0.88]$ on ambiguity against model
error. The third annotator, who is not an author of this paper, agrees with
the pipeline at $\kappa{=}0.71$ $[0.58, 0.83]$ on the three causes. Since the sample is stratified, we weight the
labels by the size of each stratum. This places the share of ambiguity
among decided swaps at $60.4\%$ $[53.0, 67.6]$ for the majority label
and at $59.5\%$ $[51.8, 66.9]$ for the third annotator alone, compared
with $61.2\%$ for the pipeline. 

\paragraph{Other judges.}
LLM judges can favour outputs of their own
family~\citep{zheng2023judge,panickssery2024self}, and our generator and
main judge both come from OpenAI. We therefore rerun Stage~3 with Gemini
3.8 Flash and Claude Opus 5.5 as a jury~\citep{verga2024juries}, with
the same prompts and database checks.  On the 150 swaps that all three judges decide, the shares are
$56.7\%$, $57.3\%$ and $52.0\%$, and the judges agree on ambiguity
against model error for $82.0\%$ of them (App.~\ref{app:judges}).
After the shared database checks, Fleiss' $\kappa$ across the three
judges is $0.76$ for ambiguity
against model error, $0.69$ for SA against the other labels, and $0.58$
for the four labels (SA, QA, ME and undecided). 

\paragraph{Other generators.}
To test whether the audited swaps are specific to our generator, we ran
\texttt{gpt-4o}, \texttt{gpt-5} and Claude Sonnet 5.5 on the 163
questions that produce swaps, without the notes (App.~\ref{app:extra}).
Of the ambiguous swaps, $76.9\%$ recur with at least one of them,
against $44.9\%$ of the model errors. With \texttt{gpt-5} and Claude, an
ambiguous swap is about three times as likely to recur as a model error.
Stronger generators repeat far fewer of the model errors. Under
ambiguity both columns are defensible, so another generator may pick
either one.

\paragraph{Failing queries.}
Of the 209 swaps, 201 occur in at least one query that execution
accuracy marks as wrong, and among the decided swaps in such queries,
$61.8\%$ are ambiguous. When we put the reference column back, 40
failing queries return the reference result, 17 of them with an
ambiguous swap, so ambiguity accounts for 0.38 points of execution
accuracy over the 4,431 generated queries. The audit attributes errors
to their causes and does not re-score the benchmark.

\paragraph{Planted ambiguity.}
AmbiQT~\citep{bhaskar2023ambiqt} provides two correct queries for each
Spider question, which differ only in a planted choice between two
synonymous columns, two synonymous tables, a column copied into a
joined table, or an aggregate stored in its own table. We run Stages 3
and 4 without any change on the two columns of each of 383 examples
(App.~\ref{app:ambiqt}). The pipeline attributes $92.2\%$ $[89.0, 94.5]$
of them to ambiguity and only $6.0\%$ $[4.0, 8.8]$ to the model. AmbiQT tests only the
recognition of ambiguity, and the human annotation covers both
directions.

\section{Conclusion}

We audited the column substitutions that one generator makes on BIRD.
Among the substitutions that receive a cause, the schema or the question
explains $61.2\%$, or $54.5\%$ when the substituted column must also
answer at the requested level of detail. The share stays above half
across judges, annotators and samples, and most ambiguous swaps recur
with other generators. Ambiguity is also more common when the two
columns lie in different tables (App.~\ref{app:perdb}). Error analyses
should therefore check a column mismatch for ambiguity before counting
it as an error of the model.

\section*{Limitations}

\paragraph{Scope.}
We audit the substitutions that one generator makes on BIRD, with three
samples per question. Other generators repeat most of the ambiguous
swaps (\S\ref{sec:results}), but an audit of their own swaps and of
other benchmarks may give different shares.

\paragraph{Annotation.}
Two of the three annotators are authors, and all three follow guidelines
that we wrote. To limit this effect, the annotators did not see our
labels or know which query is the reference, and the third annotator,
who is not an author, agrees with the pipeline about as closely as the
authors do. Swaps that did not concern the choice of column were
replaced during sampling, and these replacements were not logged
(App.~\ref{app:annotation}).

\paragraph{The reference is taken as intended.}
We take the released reference as the intended query and do not verify
it again, so a wrong reference can still receive a cause. In our sample,
the annotators judge the reference column wrong for only 1 of the 90
swaps.

\paragraph{Judgments made by an LLM.}
Our labels rest on descriptions, comparisons and quotes produced by an
LLM and may inherit its errors. SA is decided from the schema alone, so a
question that needs one form of the information, such as a single
purchase rather than a total, can still make the other column wrong.
The per-question check of \S\ref{sec:results} measures this. We reduce this risk with database
checks, judges from three model families and human annotation, but the
boundary between question ambiguity and model error remains the hardest
to decide.
\paragraph{Evidence notes.}
The generator does not receive the evidence notes of BIRD, and for 58 of
the 109 ambiguous swaps the note does not name the reference column.
When we run the generator again with the notes, these swaps recur as
often as without them. Where the note names the reference column, the
swaps become much rarer, and model errors become rarer still
(App.~\ref{app:extra}). Our shares therefore describe the setting
without notes.

\bibliography{refs}

\appendix

\section{Judge Prompts}
\label{app:prompts}

Figures~\ref{fig:p1} to~\ref{fig:p5} show the five prompts in a
shortened form that keeps the task and the output of each. Each figure
gives the instruction that the judge receives as a system message, the
input it receives as a user message, and the JSON object it returns.
Values in braces are filled in for each swap. The prompts also contain
worked examples, all taken from invented schemas about flights, music
streaming and hotels rather than from BIRD, which we replace with a
marker. Figure~\ref{fig:rule} gives the rule that turns the answers into
a label.

\begin{figure*}[p]
\begin{Verbatim}
\textbf{SYSTEM}
You are given two columns of a relational database. Describe each column on its
own.
  entity      the real-world entity that the column describes (e.g., a flight)
  attribute   what the column records about that entity (e.g., its duration),
              stated as what the value means rather than how it is stored
Use the declared type, the sample values and, where available, the description,
and give most weight to the values.
\textit{[worked examples from invented schemas]}

\textbf{USER}
[DATABASE] \{database\}
[COLUMN 1] \{table_1\}.\{column_1\}
    description: \{description_1\}
    declared type: \{type_1\}
    sample values: \{values_1\}
[COLUMN 2] \{table_2\}.\{column_2\}   (same fields)

\textbf{OUTPUT}
\{"entity_1": "...", "attribute_1": "...", "entity_2": "...", "attribute_2": "..."\}
\end{Verbatim}
\caption{Prompt P1 (Stage 3), which describes each column. The
question is not shown, since the columns are described independently of
how a query uses them.}
\label{fig:p1}

\vspace{1.2em}

\begin{Verbatim}
\textbf{SYSTEM}
You are given a description of two columns, an entity and an attribute for each,
and their sample values. Answer two yes/no questions.
Q1. Do the two columns describe the same kind of entity?
Q2. Do the two columns record the same information, that is, the same quantity or
    the same entity? They may differ only in
      level of detail   a monthly total and single purchases
      unit or format    a song length "3:41" and 221000
      encoding          an airline code and the airline's name
    Different scores, different roles (the person who placed an order and the
    person who approved it), or a value and a flag about it are different
    information.
Use the sample values as evidence.
\textit{[worked examples from invented schemas]}

\textbf{USER}
[COLUMN 1] \{table_1\}.\{column_1\}
    entity: \{entity_1\}   attribute: \{attribute_1\}   sample values: \{values_1\}
[COLUMN 2] \{table_2\}.\{column_2\}
    entity: \{entity_2\}   attribute: \{attribute_2\}   sample values: \{values_2\}

\textbf{OUTPUT}
\{"same_entity": true | false, "same_attribute": true | false,
 "difference": "none" | "level of detail" | "unit or format" | "encoding" | null,
 "why": "<one sentence>"\}
\end{Verbatim}
\caption{Prompt P2 (Stage 3), which compares the two columns using the
descriptions from P1. The question is not shown, since schema ambiguity
is a property of the schema.}
\label{fig:p2}
\end{figure*}

\begin{figure*}[p]
\begin{Verbatim}
\textbf{SYSTEM}
You are given a question and one column of a database with a short description.
Copy the exact words of the question that this column answers, or answer NONE if
no words refer to it. Copy a phrase even if another column could also answer it,
and do not paraphrase.

\textbf{USER}
[QUESTION] \{question\}
[COLUMN] \{table\}.\{column\}
    \{entity\}: \{attribute\}

\textbf{OUTPUT}
\{"span": "<exact words from the question, or NONE>"\}
\end{Verbatim}
\caption{Prompt P3 (Stage 3), which runs separately for each column of
the swap, so that the judge never chooses between the two. We keep a
span only if string search finds it in the question.}
\label{fig:p3}

\vspace{1.2em}

\begin{Verbatim}
\textbf{SYSTEM}
You are given a question, a phrase from it that was quoted for column 1, and
column 2. Could the phrase also reasonably be read as referring to column 2?
Answer yes if the words allow both readings (e.g., "most popular" for the number
of plays or the average rating), and no if reading the phrase as column 2 requires
ignoring or misreading the words (e.g., "average rent" for the amount of one
purchase). Judge the words of the phrase, not the similarity of the columns.
\textit{[worked examples from invented schemas]}

\textbf{USER}
[QUESTION] \{question\}
[PHRASE] \{span quoted for the reference column\}
[COLUMN 1] \{entity_ref\}: \{attribute_ref\}
[COLUMN 2] \{entity_gen\}: \{attribute_gen\}

\textbf{OUTPUT}
\{"second_reading": true | false, "why": "<one sentence>"\}
\end{Verbatim}
\caption{Prompt P4 (Stage 3), which asks whether the phrase quoted for
the reference column (column 1) can also be read as referring to the
generated column (column 2).}
\label{fig:p4}

\end{figure*}

\begin{figure*}[p]
\begin{Verbatim}
\textbf{SYSTEM}
You are given two columns of a database that are both foreign keys to the
same table. For a given record, do they always refer to the same row of
that table (same), or can they refer to different rows because the two
tables use it in different roles (different)? Answer unclear if the schema
does not tell.

\textbf{USER}
[COLUMN 1] \{table_1\}.\{column_1\}   description: \{description_1\}
[COLUMN 2] \{table_2\}.\{column_2\}   description: \{description_2\}
[REFERENCED TABLE] \{table\}

\textbf{OUTPUT}
\{"relation": "same" | "different" | "unclear"\}
\end{Verbatim}
\caption{Prompt P5 (Stage 2), used when both columns are foreign keys referencing the same column and no other key connects their tables. We remove
the swap only when the answer is \emph{same}.}
\label{fig:p5}

\vspace{1.2em}

\begin{Verbatim}
\textbf{if} same_attribute \textbf{and} (names differ \textbf{or} same_entity):
     \textbf{return} SA
quote each column with P3
\textbf{if} neither column is quoted:
     \textbf{return} Undecided
\textbf{if} only the generated one is quoted:
     \textbf{return} Undecided
\textbf{if} only the reference is quoted:
     \textbf{return} ME
\textbf{if} the two spans are different phrases:
     \textbf{return} ME
ask P4 on the reference span:
     \textbf{return} QA \textbf{if} second_reading \textbf{else} ME
\end{Verbatim}
\caption{The rule of Stage 3. Columns that share a name must also
describe the same kind of entity, which separates \texttt{posts.Score}
from \texttt{comments.Score}. A swap anchored only by the generated
column is left undecided, since the reference may be wrong
(\S\ref{sec:taxonomy}). The database checks of App.~\ref{app:checks}
then override the label when they apply.}
\label{fig:rule}

\end{figure*}

\section{Database Checks}
\label{app:checks}

The checks run in the order below, and the first check that applies
decides the label. If no check applies, the label of the judge is kept. Since BIRD stores
dirty values by design~\citep{li2024bird}, the checks that compare values
allow small deviations.

\paragraph{Equivalent swaps.}
For the example of \S\ref{sec:taxonomy}, the two queries are, in
simplified form:
\begin{Verbatim}
-- reference
SELECT COUNT(m.id)
FROM Match m JOIN Country c
  ON m.country_id = c.id
WHERE c.name = 'Belgium'
  AND m.season = '2008/2009';
-- generated
SELECT COUNT(*)
FROM Match m JOIN League l
  ON m.league_id = l.id
JOIN Country c
  ON l.country_id = c.id
WHERE c.name = 'Belgium'
  AND m.season = '2008/2009';
\end{Verbatim}
Stage~2 removes a swap in the three situations of
\S\ref{sec:pipeline}. A foreign key and the column it references hold
the same value wherever their tables are joined on that key. For two
foreign keys that reference the same column, we join their two tables
along a path that uses neither key, since a join on the keys themselves
would make them equal, and count the rows on which the two keys differ.
This gives 0 of 25,979 rows for \texttt{Match.country\_id} and
\texttt{League.country\_id}, but 494 of 5,369 rows for
\texttt{account.district\_id} and \texttt{client.district\_id}. When no
such path exists, the judge decides from the schema whether the two
keys refer to the same row of the referenced table
(Figure~\ref{fig:p5}). Identifiers that appear only in join conditions
are handled by the join check below.

\paragraph{Join check.}
It applies when both columns appear only in join conditions, in the
reference and in every generated query that uses the swapped column,
and the two joins connect the same two tables. We count the row pairs
each join links and the pairs both link. If both joins link the same pairs (at least $95\%$ of the larger count), the swap changes only the route and is removed in Stage~2. For instance,
joining players on \texttt{player\_fifa\_api\_id} instead of
\texttt{player\_api\_id} links 183,766 of the same 183,978 pairs of rows.
This choice is conservative. The 10 swaps removed in this way were all
labelled SA before the check, so keeping them would raise the share of
ambiguity to $63.3\%$. If they do not, the reference joins
along a declared foreign key, and the generated query joins two columns
with no declared key between them, the swap is labelled ME. For
example, joining \texttt{cards} to \texttt{foreign\_data} on
\texttt{multiverseid}, which numbers the foreign printings and not the
cards, links only 14 of 229,170 row pairs. A swap between two declared
keys that link different rows, such as the district of a branch and the
district of a client, is a real choice and is left to the judge.

\paragraph{Value check.}
We collect the string literals that a query compares with the swapped
column (by \texttt{=}, \texttt{!=}, \texttt{LIKE} or \texttt{IN}),
keeping only literals of at least three characters that contain a
letter and appear in the question. A query is judged only on a value it
searched for itself. If the generated query compares its column with
such a value, the value never occurs in that column, and it does occur
in the reference column, the swap is labelled ME. If the reference
query is in this position instead, the swap is left undecided, since a
wrong reference is outside the taxonomy. Numbers are excluded because
they occur in many columns.

\paragraph{Total check.}
For tables joined by a declared foreign key, we compare the parent
column with the sum of the child column over each parent row. For
standings and results keyed by race and the same entity, we compare
the standing with the season-to-date sum of the results. The relation
holds when it is within $1\%$ on at least $90\%$ of at least 20 rows. We test sums and running sums. A stored maximum or average could be
tested in the same way, by comparing the parent column with that
aggregate of the child column.
The check is not applied when the queries reach a table that is linked
to the child but not to the parent, since the total cannot then be
broken down as the question asks. For instance, \texttt{budget.spent}
gives the spending of each budget, but not the spending of each
member.

\paragraph{Same-fact check.}
The judge treats a value and a flag about it as different information
(Figure~\ref{fig:p2}). This check overrides that answer only when the
data show that the flag is set exactly when the value is filled. For a value $v$ that either query compares with column $Y$, we test
whether column $X$ is filled exactly on the rows where $Y{=}v$, over
the rows of one table or of two tables joined by a declared foreign
key. The relation holds on at least $95\%$ of at least 100 rows, with
each side of the split at least $5\%$ of the rows. On BIRD it holds for
\texttt{results.time} against \texttt{statusId}~$=1$ and against
\texttt{status}~$=$~``Finished'' (rate $0.999$), and fails for a flag and
a text column such as \texttt{isTextless} and \texttt{text}.

\paragraph{Effect.}
Compared with the labels of the judge alone, the join check moves 9
swaps from SA to ME and the value check moves 12 swaps to ME (9 from QA
and 3 from undecided). The total check moves 9 swaps to SA, and the
same-fact check moves 3 swaps to SA.

\section{Human Annotation}
\label{app:annotation}

All three annotators have working knowledge of SQL, and the third
annotator is not an author of this paper. The sample contains 90 swaps, one per question and at most two per
column pair, stratified by the pipeline's label at the time of sampling.
Within each label we draw swaps at random. Undecided swaps are not
sampled, since the pipeline makes no claim about them. When a drawn swap
does not concern the choice of column, namely an identifier column used
only to reach a table, a column that follows from another choice in the
same query, or a difference that comes with a different query structure,
we replace it with another random swap of the same label. The weighted
shares in \S\ref{sec:results} treat the sampled swaps of each label as
representative of all decided swaps with that label. The replacements
were made during sampling and were not logged, and the criterion was not
applied to the full set of swaps. Swaps between two key columns
approximate its first part. There are 6 such swaps among the 209, none of
them in the sample, and excluding them changes the share from $61.2\%$
to $60.9\%$. Each item shows the question, both
queries in a random order, the part of each query that uses the column,
the BIRD description and sample values of each column, and the full
schema. The annotators answer two questions. The first asks which
column fits the question, with the options A, B, both, both give the
same result, or cannot tell. The second, asked only when both columns
fit, asks whether the schema stores the same information twice or the
question can be read in two ways. An answer of A or B corresponds to ME
when it names the reference column and to a reference error when it
names the generated column. We developed the guidelines over pilot rounds whose
annotations are not used here.

\begin{table}[h]
\centering
\small
\setlength{\tabcolsep}{3pt}
\begin{tabular}{@{}p{0.40\linewidth}rp{0.50\linewidth}@{}}
\toprule
\textbf{Disagreement} & $n$ & \textbf{Example} \\
\midrule
QA vs ME: does the phrase admit a second reading? & 9 &
``State Special School'': a school's name or its type \\
SA vs QA: same information in both columns? & 5 &
a diagnosis recorded per patient and per examination \\
SA vs ME & 3 &
\texttt{isTextless} against the card's text \\
Reference wrong vs QA & 3 & ``ranked first'' \\
Cannot tell & 1 & a name absent from the sample values \\
\midrule
Total & 21 & \\
\bottomrule
\end{tabular}
\caption{The 21 swaps on which the three annotators do not all give the
same answer.}
\label{tab:anndis}
\end{table}

\section{Agreement Between Judges}
\label{app:judges}

\begin{table}[h]
\centering
\small
\setlength{\tabcolsep}{3pt}
\begin{tabular}{@{}lccc@{}}
\toprule
& \multicolumn{3}{c}{Cohen's $\kappa$ (pipeline with checks)} \\
\cmidrule(l){2-4}
\textbf{Pair} & four & ambig.\ vs ME & SA vs rest \\
\midrule
GPT, Gemini    & 0.70 & 0.82 & 0.87 \\
GPT, Claude    & 0.46 & 0.65 & 0.56 \\
Gemini, Claude & 0.57 & 0.79 & 0.63 \\
\midrule
Fleiss, all three & 0.58 & 0.76 & 0.69 \\
Fleiss, judge alone & 0.44 & 0.57 & 0.52 \\
\bottomrule
\end{tabular}
\caption{Agreement of the three judges on the 209 swaps. Ambiguity
against ME is computed on swaps that the judges compared decide. The
last row uses the judge's labels before the database checks.}
\label{tab:judges}
\end{table}

Of the 94 swaps on which the three judges differ, 51 involve an
undecided label from at least one judge. Gemini leaves $26.3\%$ of the
swaps undecided, and Claude leaves $10.5\%$. Another 17 swaps come
from two pairs in \texttt{debit\_card\_specializing} that recur across
many questions. One judge reads daily and monthly dates as one
attribute at two levels of detail, and purchase quantity and monthly
consumption as two attributes, whereas the other two judges decide
both pairs the other way. The remaining 26 swaps are differences of
cause, 21 of them between QA and ME and 5 between SA and another
label.

Against the annotators' majority label on the 90 annotated swaps, the
main judge reaches $\kappa{=}0.73$ on the three causes and $0.74$ on
ambiguity against model error, Gemini $0.80$ and $0.87$ (on the 82 swaps it decides), and Claude $0.66$
and $0.70$. Without the database checks, these values are $0.43$ and
$0.48$ for the main judge, $0.65$ and $0.76$ for Gemini (on the 79 swaps it
decides), and $0.57$ and $0.65$ for Claude, so the checks bring all three
judges closer to the annotators.

\section{AmbiQT}
\label{app:ambiqt}

AmbiQT~\citep{bhaskar2023ambiqt} provides the databases of Spider but
not the modified ones, so for each example we build a small database
that contains the planted change. Synonym columns and tables are copies
of the original, a split table holds the copied column and its key, and
an aggregate table is computed from the original. We sample 100
distinct examples of each of the column, table and join types, and we
use 83 of the 101 aggregate examples, since our builder cannot
reproduce the other 18, most of which are aggregates computed over a
join. Query~1 plays the role of the reference and query~2 the role of
the generated query. Stages 3 and 4 run without any change, and Stages
1 and 2 are skipped because the alternatives are known and
interchangeable by construction.

\begin{table}[h]
\centering
\small
\setlength{\tabcolsep}{4pt}
\begin{tabular}{@{}lrrrr@{}}
\toprule
\textbf{Planted choice} & $n$ & SA \% & SA+QA \% & ME \\
\midrule
Column synonyms     & 100 & 75.0 & 91.0 & 9 \\
Table synonyms      & 100 & 68.0 & 84.0 & 10 \\
Column in a join    & 100 & 52.0 & 98.0 & 1 \\
Stored aggregate    &  83 & 80.7 & 96.4 & 3 \\
\midrule
All                 & 383 & 68.4 & 92.2 & 23 \\
\bottomrule
\end{tabular}
\caption{The pipeline on AmbiQT, where every pair is ambiguous by
construction.}
\label{tab:ambiqt}
\end{table}

The synonyms in AmbiQT were produced automatically, and many of them
differ in meaning by name, such as \texttt{title} and
\texttt{full\_name}, \texttt{home\_town} and \texttt{residence\_city},
or \texttt{lifespan} and \texttt{years\_old}. The judge reads such pairs
as two attributes, and the quote step then finds a phrase that admits
both readings, which gives QA. A column copied into a joined table keeps
its name, and the judge describes the new table as a different kind of
thing (``a section description'' instead of ``a section''), so the rule
for columns with the same name also gives QA. A stored aggregate such as
\texttt{avg\_earnings} is often read as a different attribute from the
raw \texttt{earnings}. The total check does not apply because the
aggregate tables have no foreign key.

\section{Per-Database Results and Further Analyses}
\label{app:perdb}

\begin{table}[h]
\centering
\small
\setlength{\tabcolsep}{4pt}
\begin{tabular}{@{}lrrrrr@{}}
\toprule
\textbf{Database} & $n$ & SA & QA & ME & Und. \\
\midrule
codebase\_community      & 32 &  2 & 18 &  5 & 7 \\
formula\_1               & 32 & 13 & 12 &  5 & 2 \\
card\_games              & 26 &  2 &  7 & 14 & 3 \\
debit\_card\_specializing & 21 &  9 &  9 &  3 & 0 \\
financial                & 21 &  0 &  5 & 15 & 1 \\
toxicology               & 18 &  0 &  2 & 10 & 6 \\
student\_club            & 17 &  5 &  8 &  3 & 1 \\
thrombosis\_prediction   & 14 &  0 &  4 &  8 & 2 \\
superhero                & 11 &  0 &  2 &  3 & 6 \\
european\_football\_2     & 10 &  4 &  2 &  2 & 2 \\
california\_schools      &  7 &  2 &  3 &  1 & 1 \\
\midrule
Total                    & 209 & 37 & 72 & 69 & 31 \\
\bottomrule
\end{tabular}
\caption{Causes per BIRD database.}
\label{tab:perdb}
\end{table}

\paragraph{Second elicitation.}
A second version of Stage~3 lets the judge compare the names, types
and sample values of the two columns directly, without first writing
descriptions, while the rule and the database checks stay the same. It agrees with the main labels on ambiguity against model error in $96.6\%$ of swaps ($\kappa{=}0.93$) and on the four labels in $89.0\%$ ($\kappa{=}0.85$).

\paragraph{Schema-ambiguous swaps.}
Of the 37 schema-ambiguous swaps, 16 differ in level of detail, 5 in
encoding and 2 in unit or format, and for 2 the judge finds no difference. The
database checks find the other 12, 9 totals and 3 facts recorded twice.

\paragraph{Schema properties.}
Among decided swaps, ambiguity causes $71.8\%$ $[62.8, 79.4]$ of the 110
swaps between two tables and $44.1\%$ $[32.9, 55.9]$ of the 68 swaps
within one table. When two columns share a name, it causes $83.8\%$
$[68.9, 92.3]$ of 37 swaps, mostly as question ambiguity, against
$55.3\%$ $[47.1, 63.3]$ of 141 swaps otherwise. Ambiguity therefore
arises mostly where the schema keeps related information in several
tables.

\paragraph{Coverage.}
The matcher records 2,315 column-level differences between the
reference and the generated queries, of which 323 are swaps and 1,992
are columns that appear in only one of the two queries. The 209 labelled swaps come from 163 of the 1,477
questions. All 57 questions outside the coverage come from
\texttt{financial}, for which the generation run covered 49 of its 106
questions. For 58 of the 109 swaps that we label as ambiguous, the
evidence note of BIRD does not name the reference column.

\paragraph{Execution accuracy.}
A swap changes execution accuracy only when it is the only error in the
generated query. We test this by replacing the substituted column with
the reference column and running the query again, which needs no other
change in 239 of the 440 cases in which a query contains a swap. Of the
queries that execution accuracy marks as wrong, 40 then return the
reference result, 17 with an ambiguous swap and 23 with a model error.
The 17 amount to 0.38 points of execution accuracy over the 4,431
generated queries.
Most of the other queries contain further errors, so most swaps occur
in queries that are wrong for other reasons as well.

\paragraph{Sampling.}
A swap may appear in one, two or all three samples of a question. Among
the decided swaps that appear in the sample at temperature $0.2$, $0.4$
and $0.7$, the share of ambiguity is $66.4\%$, $60.5\%$ and $67.4\%$.

\section{Further Checks}
\label{app:extra}

\paragraph{SA against the question.}
For each SA swap, we test whether the substituted column supplies the
answer at the level of detail that the question requests, in the
direction of the swap, by running both readings on the database. Of the
16 swaps that differ in level of detail, 6 pass and 10 fail, and 9 of the
10 come from one column pair, monthly consumption against single
transactions. The transaction table holds 1,000 transactions from four
days in August 2012, so it cannot give the monthly or yearly totals that
these questions ask for. A borderline case that passes is a question about
drivers whose ``lap numbers were over 50''. The reference uses
\texttt{results.laps} (laps per race result), and the generated query uses
\texttt{lapTimes.lap} (one row per lap). The two columns differ in level of
detail, but both select 1,399 driver-races, and 1,396 of them are the
same.

\begin{table}[h]
\centering
\small
\setlength{\tabcolsep}{3pt}
\begin{tabular}{@{}lrrr@{}}
\toprule
& & \multicolumn{2}{c}{\textbf{Swap recurs}} \\
\cmidrule(l){3-4}
\textbf{Swaps} & $n$ & no notes & notes \\
\midrule
Ambiguous, note does not name ref. & 54 & 74.1 & 74.1 \\
Ambiguous, note names ref. & 50 & 70.0 & 22.0 \\
Model error & 67 & 47.8 & 19.4 \\
\bottomrule
\end{tabular}
\caption{The same generator on the 163 questions that produce swaps, run
once without the notes and once with them, over the swaps whose queries
parse in both runs (\%).}
\label{tab:notes}
\end{table}

\paragraph{Evidence notes.}
We regenerate the queries for the 163 questions that produce swaps, with
the same model and temperatures, once without the notes as a control for
sampling and once with them (Table~\ref{tab:notes}). When the note does
not name the reference column, the swap occurs as often with the notes
as without them, so the notes do not remove this ambiguity. When the note
names the reference column, the note tells the generator which column to
use, and the swap becomes much rarer. Of the decided swaps that persist
with the notes, $79.7\%$ are ambiguous.

\begin{table}[h]
\centering
\small
\setlength{\tabcolsep}{4pt}
\begin{tabular}{@{}lrr@{}}
\toprule
& \multicolumn{2}{c}{\textbf{Repeated (\%)}} \\
\cmidrule(l){2-3}
\textbf{Generator} & Ambiguous & ME \\
\midrule
\texttt{gpt-4.1-mini} (rerun) & 72.1 & 47.8 \\
\texttt{gpt-4o} & 64.8 & 39.1 \\
\texttt{gpt-5} & 67.9 & 23.2 \\
Claude Sonnet 5.5 & 49.5 & 14.5 \\
\bottomrule
\end{tabular}
\caption{Share of the audited swaps that each generator repeats on the
163 questions that produce swaps, without the notes. \texttt{gpt-5} runs
with low reasoning effort, and \texttt{gpt-5} and Claude run at their
default temperature.}
\label{tab:generators}
\end{table}

\paragraph{Other generators.}
Table~\ref{tab:generators} reports how often each generator repeats the
audited swaps. Of the decided swaps that \texttt{gpt-5} and Claude also
make, $82.2\%$ and $84.4\%$ are ambiguous. This comparison asks whether
the audited swaps are specific to our generator. It does not audit the
swaps that the other generators make on their own.

\end{document}